\documentclass{article}
\usepackage{fontspec}

\usepackage{graphicx,booktabs,array,longtable}
\usepackage{hyperref}
\usepackage[preprint]{icml2027}
\usepackage{amsmath,amssymb,mathtools}
\usepackage{caption,needspace,xurl}
\icmltitlerunning{Beyond Reconstruction: A Multi-Level Benchmark with SVG-Specific Quality Metrics for Image-to-SVG Generation}
\icmlkeywords{SVG generation, multi-level benchmark, robustness, visual abstraction, aesthetics, human preference}
\usepackage{etoolbox}
\makeatletter
\patchcmd{\printAffiliationsAndNotice}
  {\ifdefined\icmlcorrespondingauthor@text
         { }Correspondence to: \icmlcorrespondingauthor@text.
      \else
        {\bf AUTHORERR: Missing \textbackslash{}icmlcorrespondingauthor.}
      \fi}
  {}{}{\PackageError{author-info}{Unable to omit correspondence block}{Check the ICML notice macro.}}
\makeatother
\begin{document}
\twocolumn[
\icmltitle{\texorpdfstring{Beyond Reconstruction: A Multi-Level Benchmark with SVG-Specific Quality Metrics for Image-to-SVG Generation}{Beyond Reconstruction: A Multi-Level Benchmark with SVG-Specific Quality Metrics for Image-to-SVG Generation}}
% Author order confirmed by the author.
\begin{icmlauthorlist}
\icmlauthor{Rui Zhang}{hust}
\icmlauthor{Junhao Cao}{hust}
\icmlauthor{Yixin Su}{hust}
\end{icmlauthorlist}
\icmlaffiliation{hust}{School of Computer Science and Technology, Huazhong University of Science and Technology, Wuhan, China}
\vskip 0.3in
]
\printAffiliationsAndNotice{}
\begin{abstract}
Existing image-to-SVG benchmarks typically focus on individual task settings, limiting systematic evaluation across diverse input conditions. For evaluation, generic visual similarity metrics do not fully align with human preferences for photo-to-SVG abstraction, and generic aesthetic scorers face domain shift and category-dependent biases on SVGs. To address these limitations, we introduce SVG-Scope, a 3,497-sample benchmark covering clean reconstruction, restoration under 12 types of composable perturbations, and photo-to-SVG abstraction within a unified evaluation framework. We further develop SVGAes by fine-tuning a generic aesthetic model on human ratings and Human Preference-Aligned Abstraction Quality Scorer for SVGs (PAQS-SVG) by adapting visual representations using pairwise human preferences for reference-free photo-to-SVG evaluation. On their respective validation sets, SVGAes improves Spearman correlation with human ratings from 0.429 to 0.901, while PAQS-SVG improves preference prediction accuracy from DINOv2's 84.46\% to 89.50\%. Evaluations of general-purpose multimodal models, specialized SVG models, and traditional vectorization methods show that advantages in clean reconstruction do not consistently extend to restoration, compound perturbations impair geometric preservation, and higher aesthetic scores in photo-to-SVG abstraction can accompany content drift.
\end{abstract}
% Figure asset refreshed: 2026-12-08; source main_figure/drawio.pdf.
% Declared on page 1 so this double-column float appears at the top of page 2.
\begin{figure*}[!t]
  \centering
  \includegraphics[width=\textwidth]{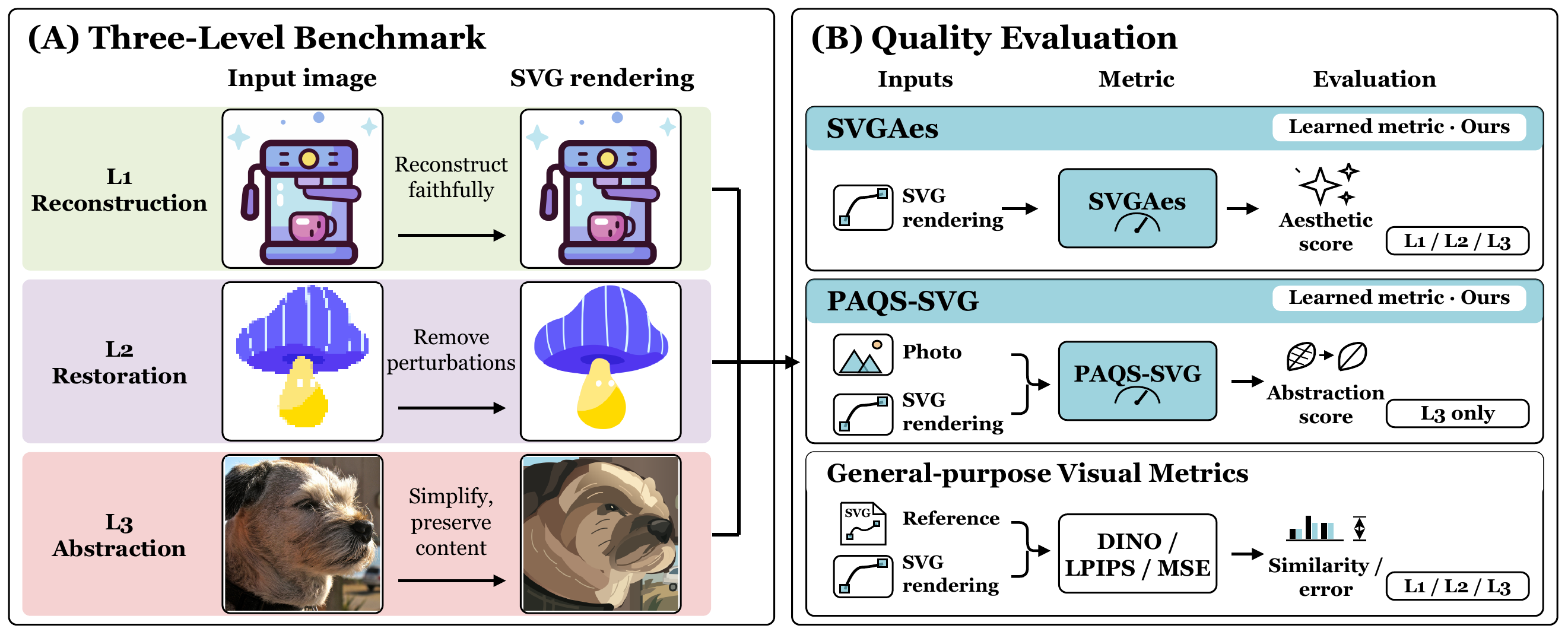}
  \caption{Overview of SVG-Scope. (A) L1 reconstructs clean graphics, L2 restores perturbed graphics, and L3 abstracts entire photographs. (B) SVGAes assesses aesthetics at all levels; PAQS-SVG assesses photo-conditioned abstraction quality in L3. DINO, LPIPS, and MSE compare outputs with clean renderings in L1/L2 and source photographs in L3. Examples use GPT-6-Sol outputs.}
  \label{fig:overview}
\end{figure*}

\section{Introduction}
\label{sec:introduction}
\label{sec:related-work}
Scalable Vector Graphics (SVG) represents visual content through paths, geometric shapes, and style attributes, providing resolution independence and element-level editability. Image-to-SVG conversion transforms raster images into vectors for scalable display, graphic editing, and design reuse. Optimization-based methods, such as DiffVG and LIVE, reconstruct input images by optimizing vector graphics parameters through differentiable rasterization~\citep{c2_diffvg2020,c2_live2022}. More recently, advances in multimodal large language models have enabled methods such as StarVector, OmniSVG, and InternSVG to combine visual understanding with sequence generation for image-conditioned SVG synthesis~\citep{c2_starvector2025,c2_omnisvg2025,c2_internsvg2026}. 

Reliable SVG benchmarks provide a foundation for comparing generation methods and identifying their capabilities and limitations. An SVG benchmark comprises two main components: task definitions and datasets that specify what models are expected to generate, and evaluation metrics that assess the quality of the resulting SVGs.

In terms of task coverage, existing SVG benchmarks typically focus on individual task settings. SVG-Bench, SVGenius, and SArena evaluate reconstruction from clean SVG renderings~\citep{c2_svgenius2025,c2_starvector2025,c2_internsvg2026}, while WildSVG extends evaluation to target graphic extraction from natural or synthetic scenes~\citep{c2_wildsvg2026}. VCode examines semantic preservation after image-to-SVG conversion, providing another perspective on abstraction~\citep{c2_vcode2025}. For real photographs, we use photo-to-SVG abstraction to denote full-image conversion that simplifies visual detail while preserving the main content. Overall, These benchmarks do not systematically characterize model capabilities across input conditions.

At the metric level, existing evaluations use pixel errors, pretrained visual similarities, or question-answering accuracy to assess generated outputs. VCode, for example, combines CodeVQA with SigLIP feature similarity~\citep{c2_vcode2025}. These measures assess semantic preservation and feature similarity, but do not explicitly distinguish appropriate visual simplification from loss of essential content in photo-to-SVG abstraction. Meanwhile, prior work has shown that adapting generic evaluators to SVGs improves agreement with human semantic-alignment judgments~\citep{aes_ref4}. For aesthetic evaluation, our experiments reveal domain shift in generic aesthetic models applied to SVGs, reflected in limited agreement with human ratings and uneven ranking performance across content categories.

To address these gaps, we combine evaluation across diverse input conditions with SVG-specific quality assessment aligned with human judgments (Figure~\ref{fig:overview}). This framework examines both how generation capabilities vary across tasks and whether visually appealing abstractions preserve source content. Our evaluations reveal that advantages in reconstruction do not consistently extend to restoration, and higher aesthetic scores can accompany content drift.

Our main contributions are:
\begin{itemize}
\item \textbf{SVG-Scope, a three-level benchmark.} We collect and curate 3,497 samples spanning clean graphic reconstruction, perturbed graphic restoration, and photo-to-SVG abstraction for reproducible capability evaluation.
\item \textbf{SVGAes, an aesthetic evaluator adapted to the SVG domain.} We fine-tune a generic aesthetic model with human SVG ratings to mitigate domain shift, improving Spearman correlation with human judgments from 0.429 to 0.901.
\item \textbf{PAQS-SVG, the first abstraction quality evaluator for photo-to-SVG abstraction.} It directly compares a source photograph with a candidate SVG rendering without a reference SVG, improving preference prediction accuracy from the original DINOv2's 84.46\% to 89.50\%.
\end{itemize}

\begin{figure*}[!t]

  \centering
  \includegraphics[width=\textwidth]{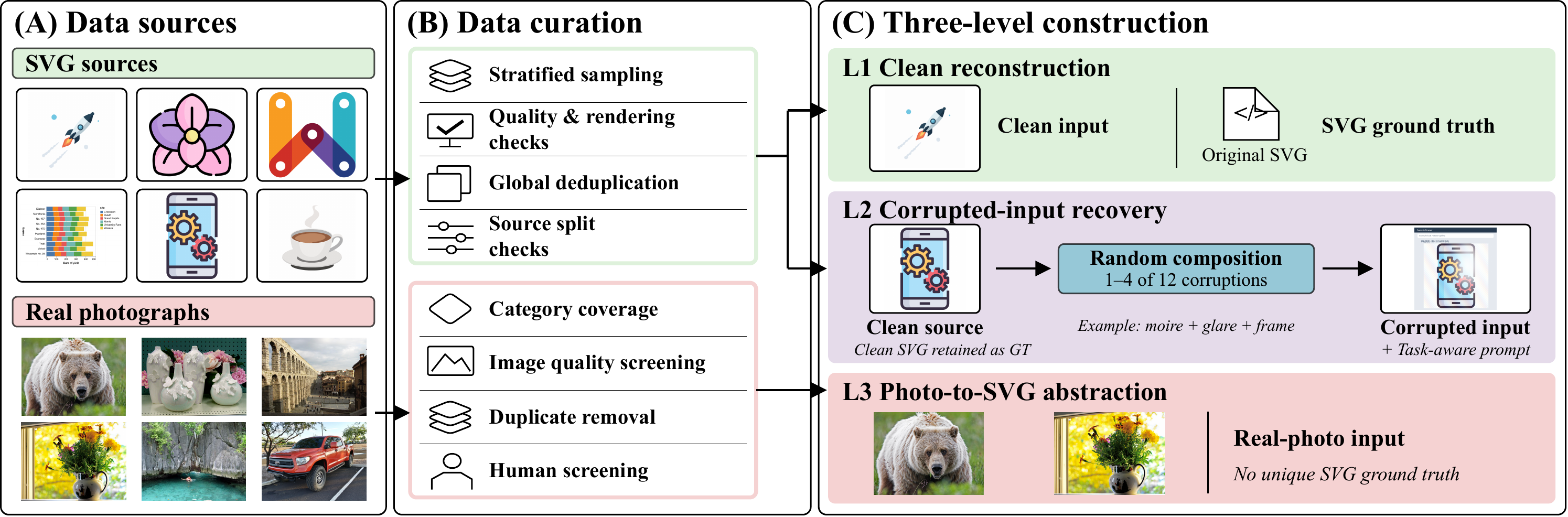}
  \caption{Dataset construction from public SVGs and real photographs. Disjoint SVG subsets support L1 reconstruction and L2 restoration with clean targets; L3 uses entire photographs for photo-to-SVG abstraction. Images illustrate the workflow.}
  \label{fig:dataset-pipeline}

\end{figure*}

\section{Task Definition}
\label{sec:task-definition}
\label{sec:task-formulation}
Given an input image $X$ and task instruction $P$, the evaluated system $F$ generates SVG code $\hat S$, which is rendered into an image $\hat Y$ by renderer $\mathcal R$:
\begin{equation}
\hat S=F(X,P),\qquad \hat Y=\mathcal R(\hat S).
\label{eq:svg-generation}
\end{equation}
Each sample is $(X,Y,P)$, where $Y$ is the evaluation reference, not an additional input. Instructions for the three levels are $P_1$, $P_2$, and $P_3$.

\begin{samepage}
\noindent\textbf{L1: Reconstruction}\par\nobreak
\noindent Given a ground-truth SVG $S_{\mathrm{GT}}$, input and reference are its clean rendering, $X=Y=\mathcal R(S_{\mathrm{GT}})$. Instruction $P_1$ requests faithful reconstruction of shapes, colors, text, layout, and layering.
\par\end{samepage}

\begin{samepage}
\noindent\textbf{L2: Restoration}\par\nobreak
\noindent Given a ground-truth SVG $S_{\mathrm{GT}}$ and its rendering $Y=\mathcal R(S_{\mathrm{GT}})$, perturbation operator $\mathcal T_\omega$ produces the input (Section~3), namely \mbox{$X=\mathcal T_\omega(Y)$}. Instruction $P_2$ specifies degradation and interference types to remove and requests restoration of the original graphic.
\par\end{samepage}

\noindent\textbf{L3: Abstraction}\par\nobreak
\noindent Input and reference are the entire real photograph $I$, with $X=Y=I$. Instruction $P_3$ requests vector abstraction of the complete image, preserving major objects, spatial relationships, composition, principal colors, and meaningful background while simplifying textures and nonessential detail.
\par

% 流程图置于第一页顶部，跨越正文双栏。

\section{Benchmark Dataset}
\label{sec:benchmark-dataset}

\subsection{Design Goals}

L1 evaluates basic SVG generation using the same data form as image-to-SVG evaluations in SVG-Bench, SVGenius, and SArena: source SVG code paired with raster renderings. Clean renderings serve as inputs for assessing shape, color, and layout reconstruction.

L2 simulates distortions and interference during online distribution, image processing, and photography to assess robust SVG generation under multimedia interference. Drawing on prior work, we use 12 perturbations: low resolution and resampling artifacts~\citep{c3_ref1}, JPEG compression and edge ringing~\citep{c3_ref2}, Gaussian blur and noise~\citep{c2_imagenetc2019}, mild elastic deformation and grid overlays~\citep{c3_ref4}, watermarks~\citep{c3_ref5}, webpage embedding~\citep{c3_ref7,c3_ref6}, and moir\'e and reflection/glare~\citep{c3_ref9,c3_ref8}. These cover resizing, compression, screenshot sharing, and screen photography. Implementations tailored to SVG restoration perturb rasterized source SVGs while retaining clean graphics as restoration targets, testing content recovery from damaged inputs.

L3 addresses abstraction and recreation of real photographs as SVGs, preserving major objects, spatial relationships, and overall composition while simplifying texture and secondary detail. Unlike L1/L2, which use SVG-derived data, L3 uses real photographs to assess models' abstraction capabilities in photo-to-SVG generation.

\subsection{Construction Pipeline}

\noindent\textbf{Data Sources.} Figure~\ref{fig:dataset-pipeline} summarizes data sourcing, curation, and three-level sample construction. SVG data come from StarVector's SVG-Stack, SVG-Emoji, SVG-Diagrams, and SVG-Fonts~\citep{c2_starvector2025}; InternSVG's SArena illustration subset~\citep{c2_internsvg2026}; VFIG-Bench~\citep{c3_ref13}; VisAnatomy~\citep{c3_ref14}; and \texttt{gilbarbara/logos}~\citep{c3_ref15}. They cover icons, illustrations, emoji, brand logos, statistical charts, relational and scientific diagrams, and glyphs. Photographs come from COCO 2017~\citep{c3_ref16}, Open Images V7~\citep{c3_ref17}, ADE20K~\citep{c3_ref18}, SUN397~\citep{c3_ref19}, Food-101~\citep{c3_ref20}, Flowers-102~\citep{c3_ref21}, and iNaturalist 2021~\citep{c3_ref22}. For SVG resources with official splits, we use test or evaluation portions and exclude training samples.

\noindent\textbf{L1/L2 Construction.} SVG sampling quotas reflect source and primary content. Validity and rendering checks exclude external-resource dependencies, embedded bitmaps, and insufficient visible content. Duplicates and near-duplicates are removed jointly across the L1/L2 collection. Accepted SVGs retain their aspect ratios and are centered on a common canvas. L1 and L2 use non-overlapping source SVGs, with mappings among source code, clean renderings, and task inputs. L1 takes clean renderings as inputs. L2 selects 1--4 of the 12 perturbation types without replacement and applies them in random order, retaining clean renderings as restoration targets. Each L2 sample records perturbation types, order, parameters, and random seeds; its restoration instruction is generated from its perturbation types.

\noindent\textbf{L3 Construction.} Photographs are collected by source labels and themes. After quality screening and deduplication, GPT-6-Sol uses a common prompt to assess their suitability for photo-to-SVG abstraction, followed by manual review of every accepted candidate. We retain 998 of 1,600 candidate photographs for L3. Each sample retains the entire photograph and includes a photo-to-SVG abstraction instruction covering the full image.

\subsection{Dataset Statistics}
\label{sec:dataset-statistics}

SVG-Scope contains 3,497 samples: 1,254 in L1, 1,245 in L2, and 998 in L3. L1/L2 cover seven content groups with similar proportions and non-overlapping sources. In L2, 60.0\% of samples contain multiple perturbations, supporting evaluation under compound corruption. L3 covers six content categories, including single subjects, interacting objects, and full scenes, assessing objects, spatial relationships, and overall composition.

\section{Evaluation Metrics}\label{sec:metrics}
\subsection{SVGAes: Aesthetic Model for SVG Generation}

\subsubsection{Background}

\textbf{Transferring generic visual evaluators to SVGs.} Generic visual representations are widely used for SVG evaluation: DINO's features underpin StarVector evaluation~\citep{aes_ref1,c2_starvector2025}, but SVGauge reports disagreement with human prompt-relevance ratings~\citep{aes_ref3}; SVG-Score improves semantic agreement through adaptation~\citep{aes_ref4}.

\textbf{Domain dependence of aesthetic evaluation.} Prior work reports limited transfer from competitive to professional photography~\citep{aes_ref5}, differences between photographic and artistic aesthetics~\citep{aes_ref6}, and insufficient coverage of typography in natural-photo benchmarks~\citep{aes_ref7}. RULER reports weaker agreement for generic aesthetic scores than dimension-specific evaluations, although its overall-quality labels are not independent aesthetic ratings~\citep{aes_ref8}. SVGEval trains scorers including aesthetics from renderings, prompts, and code~\citep{aes_ref9}. These studies motivate SVG-specific evaluation. We use independent human aesthetic ratings to adapt a generic aesthetic predictor and assess its agreement with human judgments.

As the base model and pre-adaptation control, we adopt LAION-Aesthetics Predictor V2~\citep{aes_ref11}, a CLIP-based predictor from the aesthetic-filtering approach used in LAION-5B~\citep{aes_ref10}. It maps CLIP ViT-L/14 features~\citep{aes_ref12} to scores and was trained on SAC, LAION-Logos, and AVA~\citep{aes_ref13,aes_ref11}. Fine-tuning on SVG-Aesthetic Score yields SVGAes.

\begin{figure}[!b]

\centering
\includegraphics[width=\linewidth]{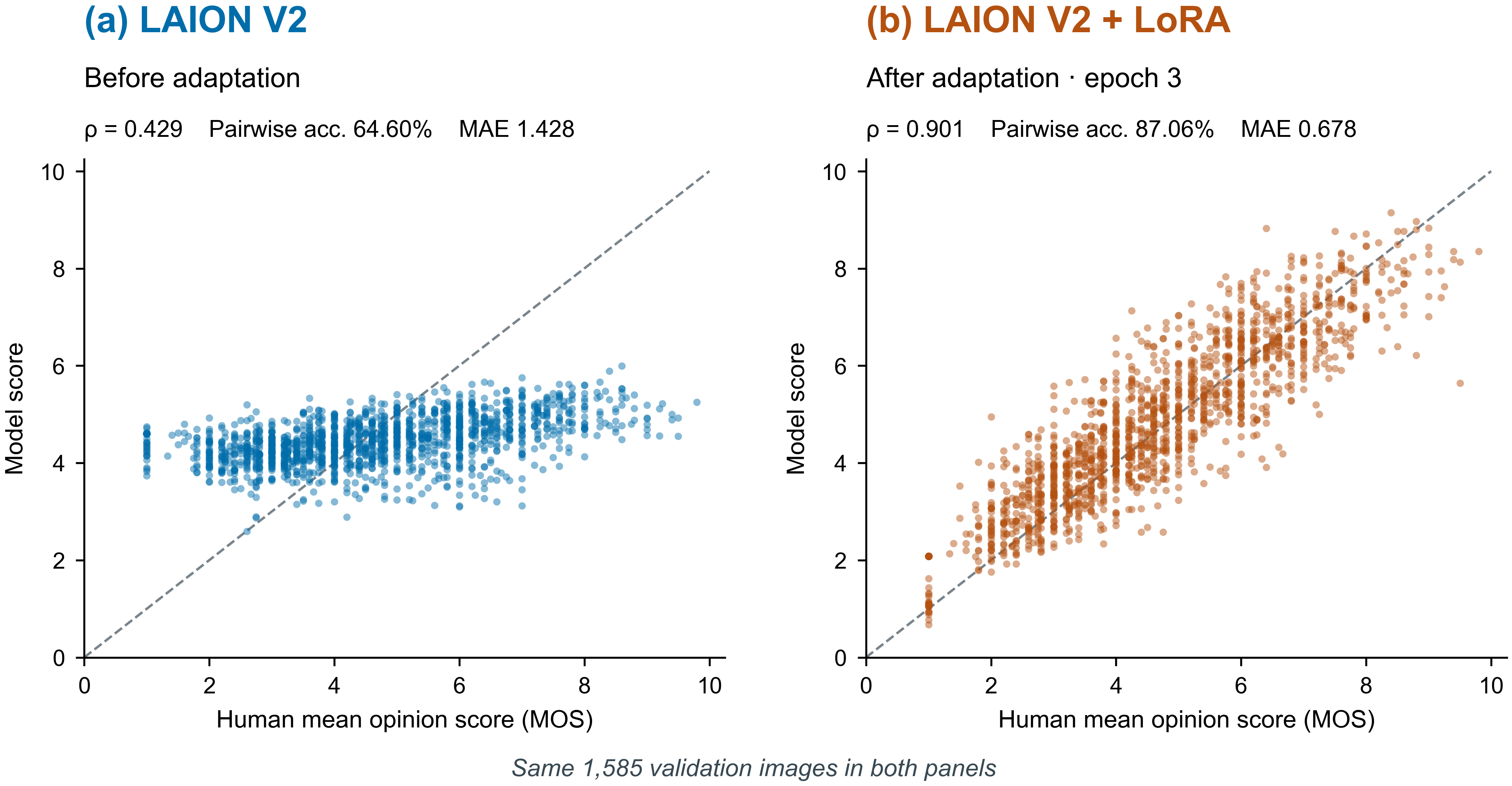}
\caption{Human MOS versus model scores on the same 1,585 validation images. Left: LAION V2; right: SVGAes (epoch 3). Dashed lines indicate equality between predicted and human scores.}
\label{fig:alignment}

\end{figure}

\subsubsection{Data Collection}

We gather five categories from multiple SVG datasets: characters and expressions, charts and infographics, icons and logos, illustrations and scenes, and typography and text. Original versions are retained, while model processing and code perturbations broaden the quality range. Versions are rendered as PNGs and annotated separately, yielding 8,418 samples including uniform-color controls for training, validation, and testing. Annotators with and without art backgrounds rate overall aesthetics from 1--10 under a partially crossed design. The mean of valid ratings is the mean opinion score (MOS). Shared samples assess inter-rater agreement: ICC(2,5)=0.917 and ordinal Krippendorff's $\alpha$=0.688.

\subsubsection{Experimental Setup and Baselines}

We adapt LAION-Aesthetics Predictor V2~\citep{aes_ref11} by introducing LoRA~\citep{aes_ref14} into its CLIP ViT-L/14 visual encoder~\citep{aes_ref12} and jointly updating the scoring head using human MOS supervision. Training and validation contain 6,340 and 1,585 images, respectively. We select the model by validation Spearman correlation and report results on this validation set. Evaluation uses Spearman's $\rho$, pairwise ranking accuracy (Pairwise Acc), and mean absolute error (MAE).

We compare against six frozen baselines: LAION-Aesthetics Predictor V2~\citep{aes_ref11}, Aesthetic Predictor V2.5~\citep{aes_ref15}, MUSIQ-AVA~\citep{aes_ref16}, AesCLIP-IAA~\citep{aes_ref17}, NIMA-AVA (VGG16)~\citep{aes_ref18}, and TOPIQ-IAA (Swin-B)~\citep{aes_ref19}, covering lightweight visual predictors and models with AVA aesthetic supervision~\citep{aes_ref13}. All methods use the same validation set, with original LAION V2 as the direct pre-adaptation control.

\subsubsection{Results}

The six frozen baselines achieve validation Spearman's $\rho$ of 0.138--0.438. Aesthetic Predictor V2.5 has the highest ranking agreement ($\rho$=0.438, Pairwise Acc=65.20\%), and AesCLIP-IAA the lowest MAE (1.402). SVGAes improves original LAION V2's $\rho$ from 0.429 to 0.901 and Pairwise Acc from 64.60\% to 87.06\%, reducing MAE from 1.428 to 0.678 and outperforming all frozen baselines on these metrics. Figure~\ref{fig:alignment} relates human mean ratings to model scores before and after adaptation. Large ranking improvements persist after excluding pixel-uniform/blank images.

The original model's ranking ability varies across categories. In Table~\ref{tab:category}, LAION V2 achieves $\rho$=0.578 for illustrations and scenes, but only 0.224 for icons and logos and $-$0.132 for typography and text. The positive overall correlation thus conceals a negative correlation within typography and text. After adaptation, $\rho$ reaches 0.805--0.878 across the five categories, including 0.840 for typography and text. Fine-tuning improves overall ranking agreement and narrows performance differences across content categories. All 76 designated uniform-color controls have human ratings of 1, so their within-category correlation is undefined and reported as null.

\par\noindent\begin{minipage}{\linewidth}\captionsetup{type=table}
\centering
\caption{Ranking agreement by content category on the validation set. Before denotes LAION V2; After denotes SVGAes. $\Delta\rho$ denotes After minus Before.}
\label{tab:category}
\small\setlength{\tabcolsep}{2pt}\renewcommand{\arraystretch}{1.13}
\begin{tabular*}{\linewidth}{@{}p{0.38\linewidth}@{\extracolsep{\fill}}rrrr@{}}
\toprule
Content category & $N$ & Before $\rho$ & After $\rho$ & $\Delta\rho$\\
\midrule
Characters and expressions & 295 & 0.553 & 0.878 & +0.325\\
Charts and infographics & 291 & 0.410 & 0.827 & +0.417\\
Icons and logos & 307 & 0.224 & 0.805 & +0.581\\
Illustrations and scenes & 294 & 0.578 & 0.822 & +0.244\\
Fonts and text & 322 & -0.132 & 0.840 & +0.972\\
Uniform-color controls & 76 & \texttt{null} & \texttt{null} & ---\\
\bottomrule
\end{tabular*}

\end{minipage}
\par

\subsection{PAQS-SVG: Human Preference-Aligned Abstraction Quality Scorer for SVGs}
\label{sec:paqs}

\subsubsection{Background}

\textbf{From appearance reconstruction to visual abstraction.} Photo--SVG differences may represent information loss or appropriate simplification. With no unique ground-truth SVG typically available, pixel proximity alone cannot distinguish them. Perceptual-metric research also documents gaps between traditional metrics and human judgments~\citep{paqs_lpips}.

\begin{figure}[tbp]

\centering
\includegraphics[width=\linewidth]{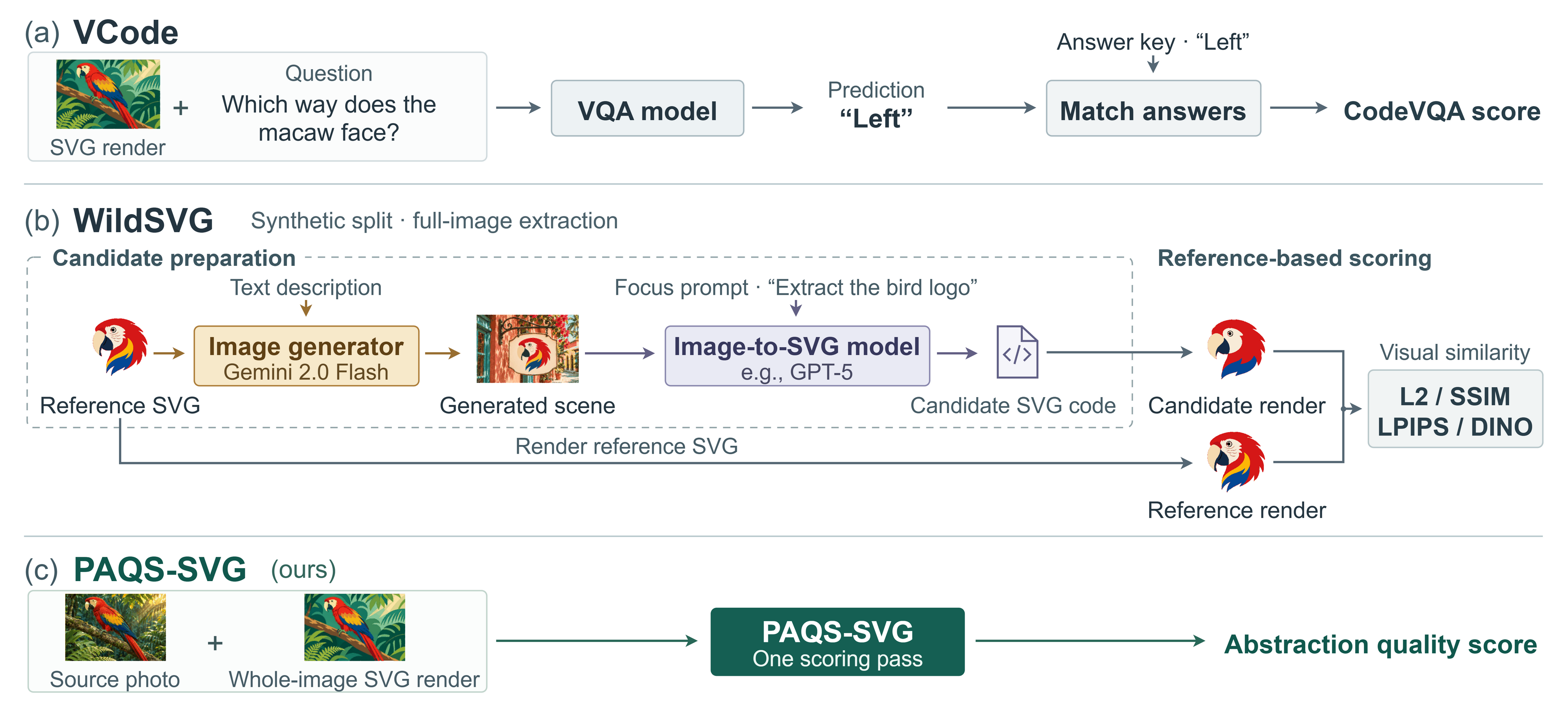}
\caption{Evaluation approaches: VCode's CodeVQA, reference-based evaluation on WildSVG's synthetic subset, and photo-conditioned scoring with PAQS-SVG. Assets are illustrative.}
\label{fig:paqs-routes}

\end{figure}

\textbf{Existing evaluation routes.} Figure~\ref{fig:paqs-routes} contrasts WildSVG's reference-based graphic recovery~\citep{c2_wildsvg2026}, illustrated using its synthetic subset, with VCode's question-based semantic evaluation~\citep{c2_vcode2025} and our photo-conditioned preference scoring. For learning such preference scores, DreamSim provides a methodological precedent by adapting visual representations to human similarity judgments on synthetic triplets~\citep{paqs_dreamsim}.

PAQS-SVG scores content retained through appropriate simplification relative to the source photograph, without reference SVGs or image-specific questions. It complements SVGAes, which evaluates intrinsic visual aesthetics.

\subsubsection{Data Collection}
We collect diverse real photographs from Open Images~\citep{c3_ref17}, COCO~\citep{c3_ref16}, and Unsplash Dataset Lite~\citep{paqs_unsplash}. After VLM screening for photo-to-SVG abstraction suitability, multiple SVG models generate candidates under common conversion requirements.
Humans compare two candidates for the same photograph given its source and task instruction. Pairs are distributed across photographs rather than exhaustively enumerated within a few groups. Labels permit strict preference, equal quality, or uncertainty. Only strict preferences are used for training; ambiguous results are not forced into an ordering. Training and validation use 2,741 valid pairs from 923 photographs, split by source photograph. These data train the scorer and are counted separately from the L3 benchmark in Section~3.

\subsubsection{Preference-Aligned Scoring}
\begin{figure}[!t]
% Match the established top-of-column figure position.
\vspace*{-2pt}

\centering
\includegraphics[width=\linewidth]{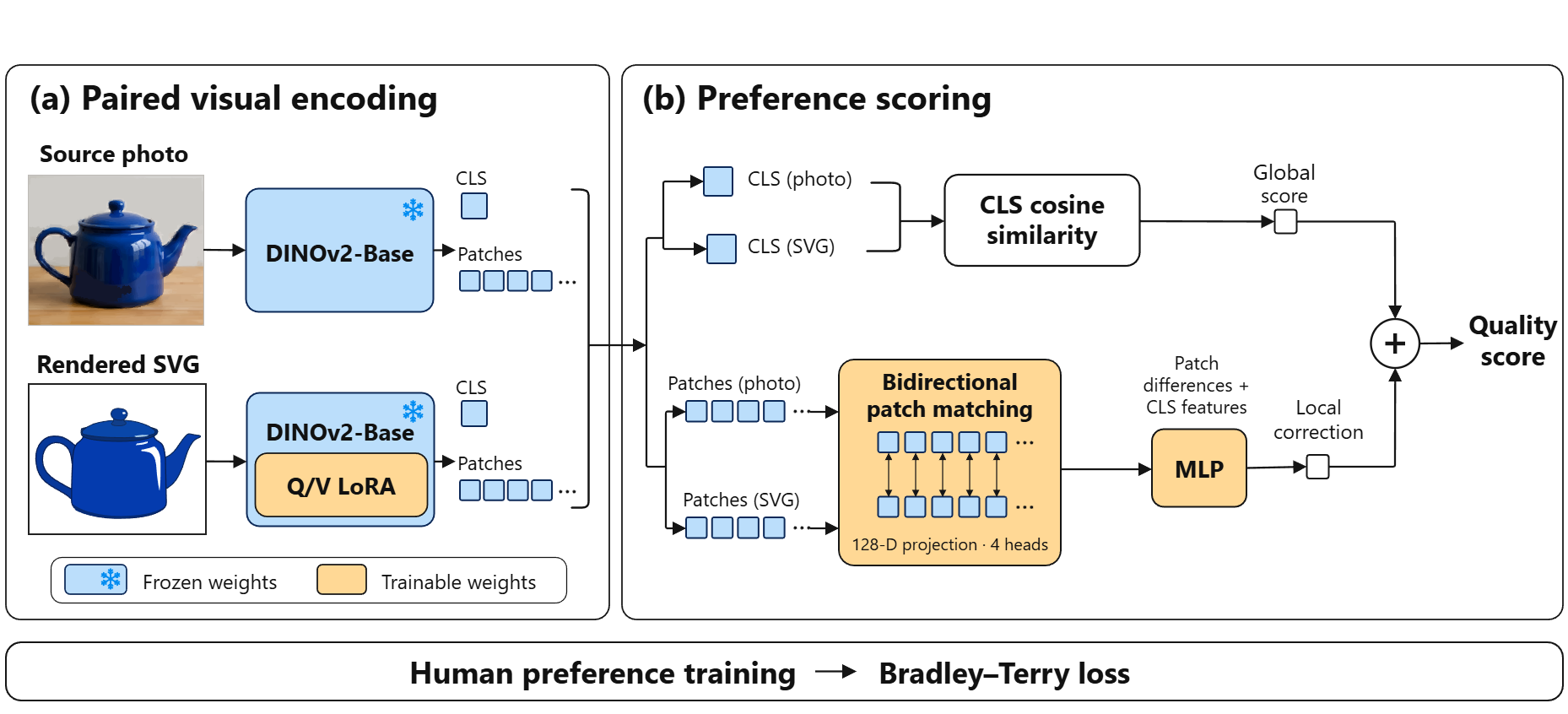}
\caption{PAQS-SVG architecture. The photograph branch retains pretrained DINOv2 representations, while the SVG branch is adapted through Q/V LoRA. Global CLS cosine similarity is added to a correction from bidirectional local matching to obtain the candidate quality score. Only the adapters and correction branch are trained.}
\label{fig:paqs-architecture}

\end{figure}

\textbf{Asymmetric visual encoding.}
As shown in Figure~\ref{fig:paqs-architecture}, we use DINOv2-Base~\citep{aes_ref1} as the visual backbone with frozen pretrained weights. Because photo-to-SVG inputs have asymmetric distributions, LoRA~\citep{aes_ref14} is enabled only for SVG encoding. Given photograph $I$ and candidate rendering $R$, their features are
\begin{equation}
 (g_I,P_I)=E_0(I),\quad (g_R,P_R)=E_{\theta}(R),
\end{equation}
\suppressfloats[t]

where $g$ denotes global CLS features and $P$ local patch features. $E_0$ and $E_{\theta}$ share pretrained parameters, with trainable low-rank increments enabled only in the latter. This preserves the original photo representation and concentrates adaptation on SVG inputs.

\textbf{Global similarity and local correction.}
The global branch computes cosine similarity between CLS features:
\begin{equation}
 s_{\mathrm{global}}(I,R)=\frac{g_I^\top g_R}{\|g_I\|_2\|g_R\|_2}.
\end{equation}

Let $a$ and $b$ be projected global features and $d_I$ and $d_R$ pooled bidirectional matching residuals. The local correction and final score are
\begin{align}
 c_{\theta}(I,R)&=h_{\theta}([a,b,|a-b|,a\odot b,d_I,d_R]),\\
 s_{\theta}(I,R)&=s_{\mathrm{global}}(I,R)+c_{\theta}(I,R),
\end{align}
Here $[\cdot]$ denotes concatenation, $\odot$ element-wise multiplication, and $h_{\theta}$ a two-layer MLP. The correction head's final layer and LoRA increments are initialized to produce zero output, so the initial score equals original DINOv2 global cosine similarity. The output is a scalar for ranking candidates.

\textbf{Human preference supervision.}
For photograph $I_i$, denote the human-preferred candidate by $R_i^+$ and the other by $R_i^-$. Following the Bradley--Terry pairwise comparison model~\citep{paqs_bradleyterry}, temperature-scaled score differences define preference probabilities:
\begin{equation}
 p_{\theta}(R_i^+\succ R_i^-\mid I_i)
 =\sigma\!\left(\frac{s_{\theta}(I_i,R_i^+)-s_{\theta}(I_i,R_i^-)}{\tau}\right),
\end{equation}
where $\tau$ is the temperature. We minimize negative log-likelihood with equal weight per source photograph:
\begin{equation}
 \mathcal L=-\frac{1}{|\mathcal G|}\sum_{g\in\mathcal G}
 \frac{1}{|\mathcal P_g|}\sum_{i\in\mathcal P_g}\log p_{\theta}(R_i^+\succ R_i^-\mid I_i).
\end{equation}
$\mathcal G$ denotes source photographs and $\mathcal P_g$ their strict preference pairs. Averaging first within photographs and then across them prevents photographs with more annotations from receiving greater weight. After pairwise preference training, scoring requires only a source photograph and one candidate rendering.

\begin{figure*}[t]
\centering
\begin{minipage}[t]{0.158\textwidth}\centering
\fontsize{7}{8}\selectfont Input\par\vspace{2pt}
\parbox[c][25mm][c]{\linewidth}{\centering\includegraphics[width=\linewidth,height=24mm,keepaspectratio]{img/Figure_09_l3_cases/L3C_0002_input.jpg}}
\end{minipage}\hfill
\begin{minipage}[t]{0.158\textwidth}\centering
\fontsize{7}{8}\selectfont GPT-6-Sol\par\vspace{2pt}
\parbox[c][25mm][c]{\linewidth}{\centering\includegraphics[width=\linewidth,height=24mm,keepaspectratio]{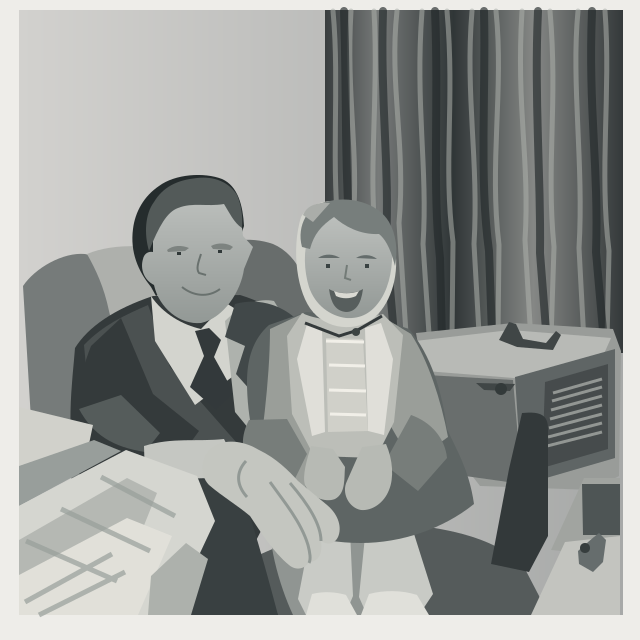}}
\end{minipage}\hfill
\begin{minipage}[t]{0.158\textwidth}\centering
\fontsize{7}{8}\selectfont Gemini-3.8-Flash\par\vspace{2pt}
\parbox[c][25mm][c]{\linewidth}{\centering\includegraphics[width=\linewidth,height=24mm,keepaspectratio]{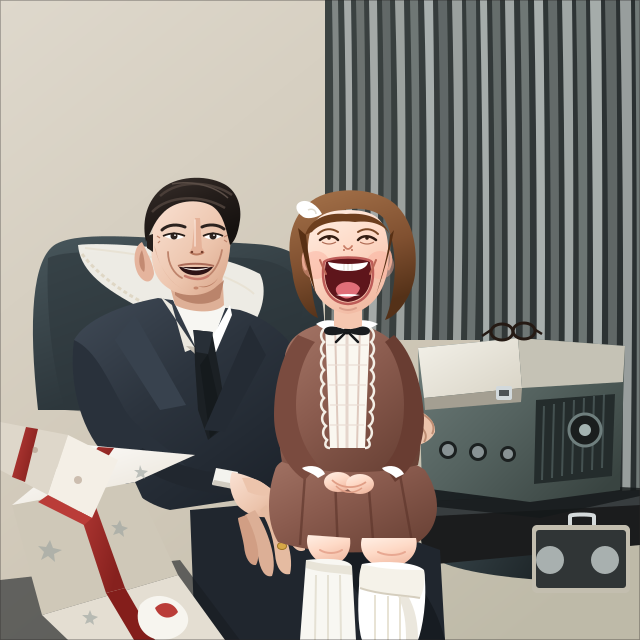}}
\end{minipage}\hfill
\begin{minipage}[t]{0.158\textwidth}\centering
\fontsize{7}{8}\selectfont Input\par\vspace{2pt}
\parbox[c][25mm][c]{\linewidth}{\centering\includegraphics[width=\linewidth,height=24mm,keepaspectratio]{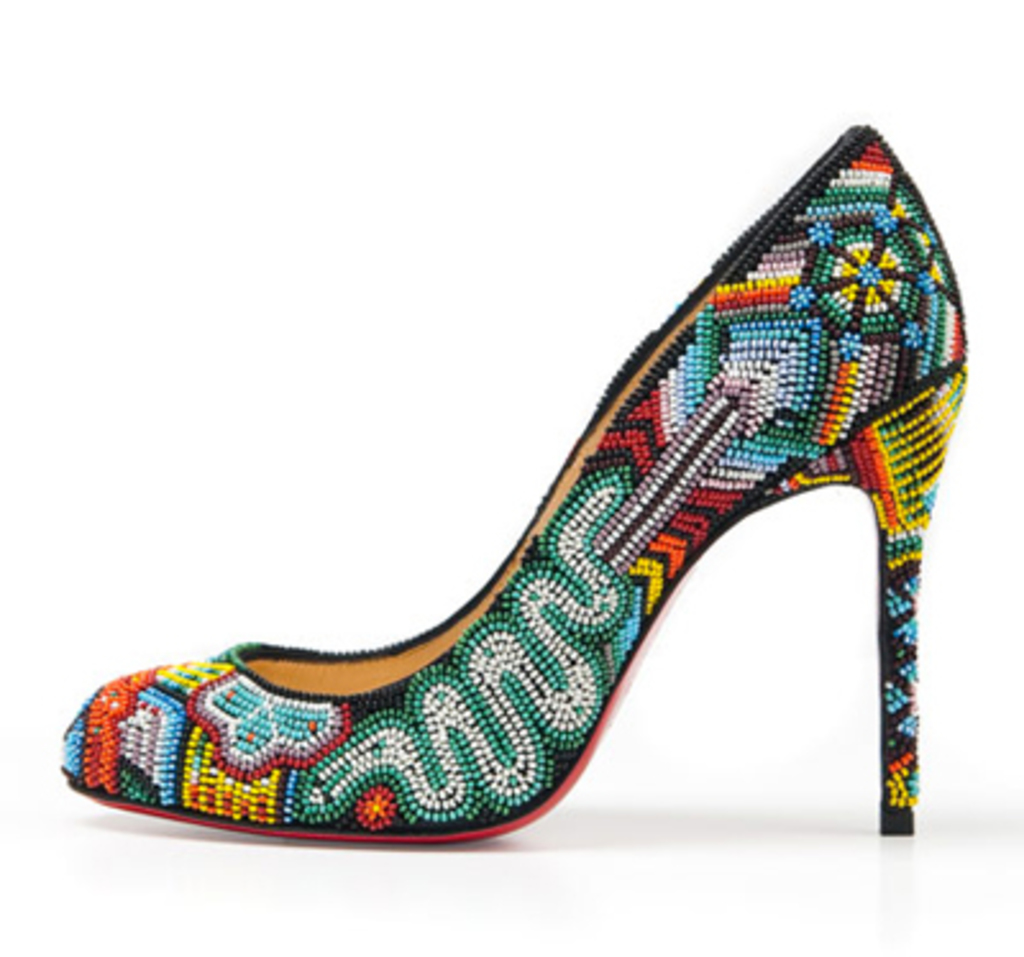}}
\end{minipage}\hfill
\begin{minipage}[t]{0.158\textwidth}\centering
\fontsize{7}{8}\selectfont GPT-6-Sol\par\vspace{2pt}
\parbox[c][25mm][c]{\linewidth}{\centering\includegraphics[width=\linewidth,height=24mm,keepaspectratio]{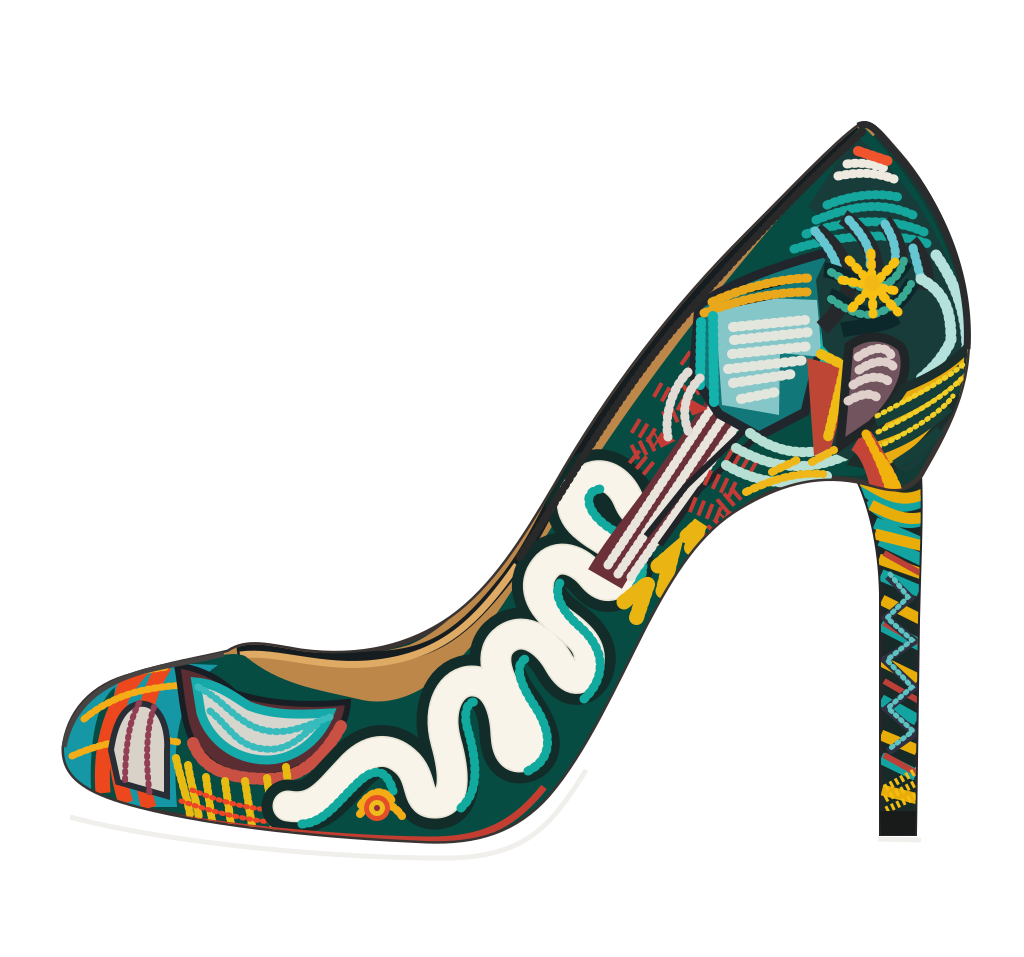}}
\end{minipage}\hfill
\begin{minipage}[t]{0.158\textwidth}\centering
\fontsize{7}{8}\selectfont Gemini-3.8-Flash\par\vspace{2pt}
\parbox[c][25mm][c]{\linewidth}{\centering\includegraphics[width=\linewidth,height=24mm,keepaspectratio]{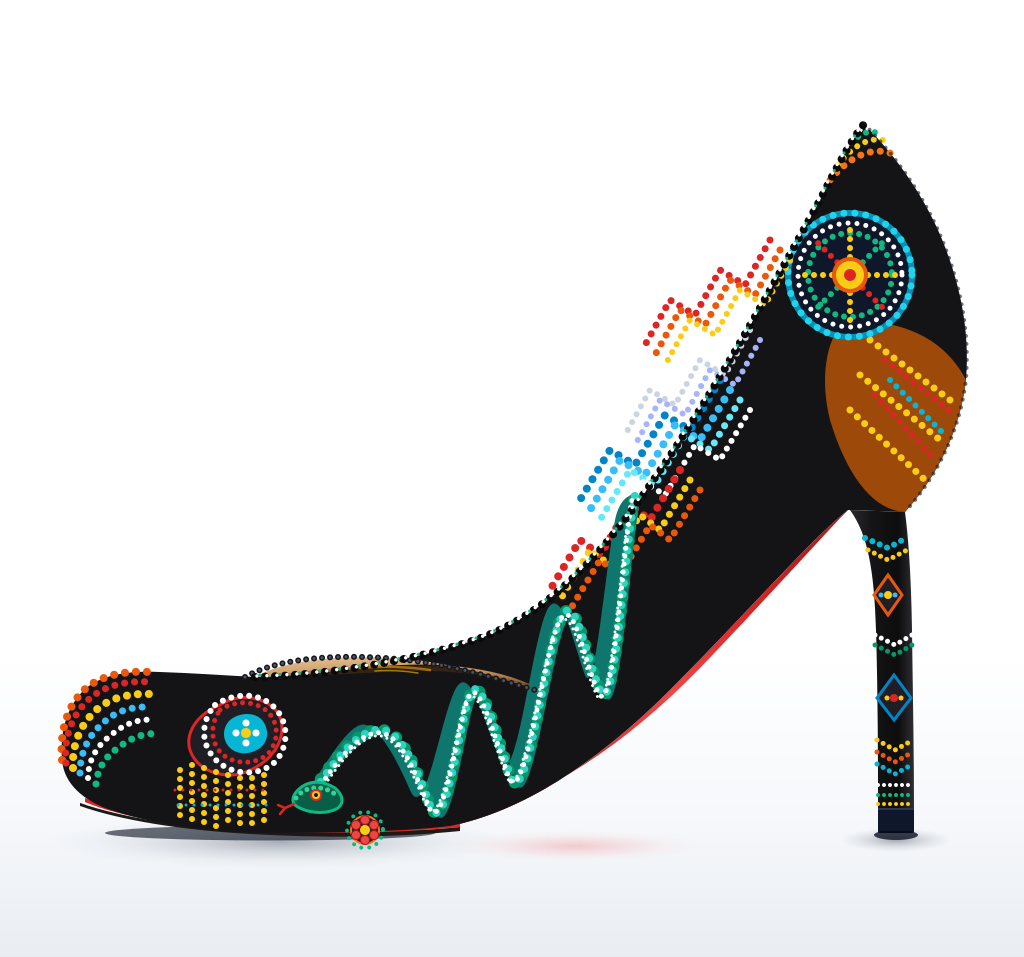}}
\end{minipage}
\caption{Content preservation in L3. The left triplet shows L3C\_0002 and the right triplet L3C\_0914. Each contains the source photograph, GPT output, and Gemini output, illustrating changes in pose, color, and shoe patterns.}
\label{fig:l3-cases}
\end{figure*}

\subsubsection{Experimental Setup and Baselines}

We split 2,741 strict preference pairs by photograph into training and validation, containing 2,284 pairs from 768 photographs and 457 pairs from 155 photographs, respectively. No source photograph or its candidates crosses the split. Only SVG-encoder LoRA and scoring modules are updated; remaining backbone parameters are frozen.

On identical photographs and candidate pairs, we compare six frozen baselines: DINOv2, LPIPS~\citep{paqs_lpips}, DreamSim, SigLIP2~\citep{paqs_siglip2}, MSE, and SSIM~\citep{paqs_ssim}. DINOv2 is the direct pre-adaptation control and DreamSim an existing human visual similarity metric. Pairwise Acc assigns 1, 0, and 0.5 to correct, incorrect, and tied predictions and averages over strict-preference pairs. We also evaluate the 441 pairs remaining after excluding any pair with a blank candidate to examine the influence of blanks.

\par\noindent\begin{minipage}{\linewidth}\captionsetup{type=table}
\centering
\caption{Human preference agreement on the same validation set. Nonblank excludes pairs containing a blank candidate. Bold indicates the highest value in the table, not statistical significance.}
\label{tab:paqs-baselines}
\small\setlength{\tabcolsep}{3pt}
\begin{tabular}{@{}lrrr@{}}
\toprule
Method & Correct/457 & Acc.(\%) & \shortstack{Nonblank\\Acc.(\%)}\\
\midrule
PAQS-SVG & \textbf{409} & \textbf{89.50} & \textbf{89.12}\\
DreamSim & 395 & 86.43 & 85.94\\
DINOv2 & 386 & 84.46 & 83.90\\
LPIPS & 385 & 84.25 & 83.90\\
SigLIP2 & 373 & 81.62 & 80.95\\
MSE & 367 & 80.31 & 79.59\\
SSIM & 334 & 73.09 & 72.56\\
\bottomrule
\end{tabular}
\end{minipage}
\par

\subsubsection{Results}
In Table~\ref{tab:paqs-baselines}, PAQS-SVG correctly predicts 409 of 457 validation preferences (89.50\% Pairwise Acc). It correctly predicts 23 more pairs than original DINOv2, a gain of 5.03 percentage points, and 14 more than DreamSim, the strongest frozen baseline, a gain of 3.06 points. Task-specific human preference supervision improves the ranking of photo-to-SVG abstractions by the original representation.

After excluding 16 pairs containing blanks, PAQS-SVG achieves 89.12\% accuracy, compared with DreamSim's 85.94\% and original DINOv2's 83.90\%. Its advantage therefore does not arise solely from identifying blank candidates.

\setlength{\headheight}{12pt}
\setlength{\footskip}{4pt}

\section{Experiments and Analysis}

\subsection{Experimental Setup}

Evaluation covers L1 reconstruction, L2 restoration, and L3 photo-to-SVG abstraction with 1,254, 1,245, and 998 images. L1/L2 compare GPT-6-Sol, Qwen3.8-Max, Claude-Opus-5.5, and Gemini-3.8-Flash as general-purpose multimodal models; specialized generators StarVector-8B and OmniSVG-8B; and VTracer, DiffVG, and LIVE. L3 compares the four general-purpose models.

General-purpose models use level-specific prompts, medium reasoning effort, and a maximum output length of 65,536 tokens. L2 instructions specify applied perturbations and request clean-graphic restoration; L3 requests photo-to-SVG abstraction preserving major objects, composition, and meaningful background. Specialized models and traditional methods use their native image-input interfaces. Outputs are saved as native SVGs and rendered for scoring.

L1/L2 use clean SVG references. Reference and generated SVGs are rendered directly at $512\times512$ and evaluated using DINO, LPIPS, MSE, and SVGAes. DINO and LPIPS follow StarVector's implementation; DINO averages all tokens before computing $(\cos+1)/2$. L3 uses the original photo as reference, adds PAQS-SVG, and uses DINOv2 CLS cosine similarity and standard VGG LPIPS. DINO and LPIPS should be interpreted according to these level-specific implementations. Tables report means over all samples, with generation or rendering failures scored as white images.

\begin{table}[!b]
\centering
\caption{L1 clean graphic reconstruction (1,254 images).}
\label{tab:l1_model_performance}
\fontsize{8}{10}\selectfont
\setlength{\tabcolsep}{2pt}
\renewcommand{\arraystretch}{1.08}
\begin{tabular*}{\linewidth}{@{}l@{\extracolsep{\fill}}rrrr@{}}
\toprule
Model & DINO$_{\mathrm{SV}}$ $\uparrow$ & LPIPS$_{\mathrm{SV}}$ $\downarrow$ & MSE $\downarrow$ & SVGAes $\uparrow$ \\
\midrule
GPT-6-Sol & \textbf{0.9922} & \textbf{0.0235} & 0.0085 & \textbf{6.2083} \\
Qwen3.8-Max & 0.9782 & 0.0723 & 0.0213 & 6.0000 \\
Claude-Opus-5.5 & 0.9891 & 0.0449 & 0.0134 & 6.1464 \\
Gemini-3.8-Flash & 0.9650 & 0.1324 & 0.0466 & 5.7766 \\
\midrule
StarVector-8B & 0.8555 & 0.2189 & 0.0860 & 3.7744 \\
OmniSVG-8B & 0.8615 & 0.2150 & 0.1158 & 4.1345 \\
\midrule
VTracer & 0.9382 & 0.0834 & 0.0113 & 5.2908 \\
DiffVG & 0.8902 & 0.0820 & 0.0053 & 4.7906 \\
LIVE & 0.9579 & 0.0438 & \textbf{0.0035} & 5.6391 \\
\midrule
Blank & 0.6559 & 0.3098 & 0.1421 & 1.1467 \\
\bottomrule
\end{tabular*}
\par\vspace{4pt}
{\fontsize{7.5}{9}\selectfont\raggedright Full-set means; failed outputs are scored as white images. Bold indicates the column best. DINO$_{\mathrm{SV}}$ and LPIPS$_{\mathrm{SV}}$ follow the StarVector implementation.\par}
\end{table}

\subsection{Main Evaluation Results}

\textbf{Faithful fitting and restoration require different capabilities.} LIVE achieves the lowest MSE on clean graphics in Table~\ref{tab:l1_model_performance}, whereas GPT leads in Table~\ref{tab:l2_model_performance}. L1 inputs are target appearances, so pixel fitting directly optimizes the objective. L2 inputs contain material to remove, requiring separation of original graphics from interference. The change in the leading method across the independent L1/L2 sample pools shows that accurate fitting of clean graphics does not ensure the best restoration performance.

\begin{table}[!b]
\centering
\caption{L2 perturbed graphic restoration (1,245 images).}
\label{tab:l2_model_performance}
\fontsize{8}{10}\selectfont
\setlength{\tabcolsep}{2pt}
\renewcommand{\arraystretch}{1.08}
\begin{tabular*}{\linewidth}{@{}l@{\extracolsep{\fill}}rrrr@{}}
\toprule
Model & DINO$_{\mathrm{SV}}$ $\uparrow$ & LPIPS$_{\mathrm{SV}}$ $\downarrow$ & MSE $\downarrow$ & SVGAes $\uparrow$ \\
\midrule
GPT-6-Sol & 0.9727 & \textbf{0.0626} & \textbf{0.0130} & 5.9510 \\
Qwen3.8-Max & 0.9674 & 0.1034 & 0.0280 & 5.9265 \\
Claude-Opus-5.5 & \textbf{0.9762} & 0.0737 & 0.0186 & \textbf{5.9906} \\
Gemini-3.8-Flash & 0.9513 & 0.1740 & 0.0611 & 5.6984 \\
\midrule
StarVector-8B & 0.7203 & 0.3181 & 0.1348 & 2.3668 \\
OmniSVG-8B & 0.7588 & 0.3337 & 0.2251 & 3.3213 \\
\midrule
VTracer & 0.8765 & 0.1876 & 0.0343 & 4.6027 \\
DiffVG & 0.8337 & 0.2160 & 0.0317 & 4.3571 \\
LIVE & 0.8803 & 0.1966 & 0.0311 & 4.7269 \\
\midrule
Blank & 0.6546 & 0.3092 & 0.1361 & 1.1467 \\
\bottomrule
\end{tabular*}
\par\vspace{4pt}
{\fontsize{7.5}{9}\selectfont\raggedright Full-set means; failed outputs are scored as white images. Bold indicates the column best. DINO$_{\mathrm{SV}}$ and LPIPS$_{\mathrm{SV}}$ follow the StarVector implementation.\par}
\end{table}

\textbf{Restoration has separable evaluation dimensions.} On L2, Claude leads in DINO and SVGAes, while GPT is stronger in LPIPS and MSE. Claude better preserves the features captured by DINO and produces higher aesthetic scores, whereas GPT more closely matches reference renderings under LPIPS and MSE. The leading method therefore depends on the evaluation dimension.

\begin{table}[t]
\centering
\caption{L3 photo-to-SVG abstraction (998 images).}
\label{tab:l3_model_performance}
\fontsize{8}{10}\selectfont
\setlength{\tabcolsep}{2pt}
\renewcommand{\arraystretch}{1.08}
\begin{tabular*}{\linewidth}{@{}l@{\extracolsep{\fill}}rrrrr@{}}
\toprule
Model & PAQS $\uparrow$ & DINO $\uparrow$ & LPIPS $\downarrow$ & MSE $\downarrow$ & SVGAes $\uparrow$ \\
\midrule
GPT-6-Sol & \textbf{0.5495} & \textbf{0.5139} & \textbf{0.5540} & \textbf{0.0498} & 6.0007 \\
Qwen3.8-Max & 0.3228 & 0.3869 & 0.6294 & 0.0775 & 5.9571 \\
Claude-Opus-5.5 & 0.3014 & 0.3659 & 0.6229 & 0.0667 & 5.4200 \\
Gemini-3.8-Flash & 0.4024 & 0.4291 & 0.6312 & 0.0844 & \textbf{6.0896} \\
\bottomrule
\end{tabular*}
\par\vspace{4pt}
{\fontsize{7.5}{9}\selectfont\raggedright Full-set means; failed outputs are scored as white images. PAQS uses epoch-2 weights; DINO is CLS cosine similarity, and LPIPS uses the standard implementation.\par}
\end{table}

\textbf{Photo-to-SVG abstraction requires constrained recreation.} GPT achieves the highest PAQS in Table~\ref{tab:l3_model_performance}, while Gemini leads in aesthetics. Gemini ranks last in aesthetics among general-purpose models on L1/L2 but first on L3. Photos allow texture simplification and rearrangement of drawing details, yet aesthetic advantages under this freedom do not necessarily coincide with content preservation. L3 exposes a requirement not directly covered by clean reconstruction: producing vector style while retaining objects, spatial relationships, and principal visual attributes.

\subsection{Analysis across Tasks and Evaluation Dimensions}

\textbf{DINO scores decrease as perturbation count increases.} Grouping per-image results in Table~\ref{tab:l2_model_performance} by perturbation count shows monotonically decreasing DINO from 1 to 4 perturbations for all nine methods. Groups contain 498, 381, 241, and 125 images. From one to four perturbations, DINO decreases by 0.0256 for GPT, 0.0155 for Claude, and 0.0702, 0.0837, and 0.0700 for LIVE, StarVector, and OmniSVG. With four perturbations, GPT's LPIPS is 0.0894 versus Claude's 0.0985, while Claude retains higher DINO. Claude combines a smaller DINO decline with higher feature similarity, while GPT retains lower perceptual error under four perturbations.

\textbf{Methods differ in their sensitivity to perturbation types.} In the perturbation groups, which include compound corruptions, LIVE is particularly sensitive to webpage interference. On the 228 images containing this interference, LIVE's LPIPS is 0.3872 versus GPT's 0.0762. Removing browser interfaces and restoring graphic placement exceeds directly fitting the entire input image. GPT and Claude both attain their lowest perturbation-group DINO on 221 samples with elastic deformation, at 0.9347 and 0.9586. Recovering altered geometry remains difficult even when instructions identify the perturbation.

\textbf{Per-image evidence separates aesthetics from content preservation.} Among 942 L3 photographs successfully processed by both GPT and Gemini, Gemini has higher aesthetic scores on 561, but lower PAQS on 443 of these, or 79.0\%. The aesthetic advantage of Gemini therefore frequently coincides with lower photo-conditioned preference scores for the same input, extending the aggregate differences in Table~\ref{tab:l3_model_performance} to individual photographs.

\subsection{Representative Cases and Failure Analysis}

Figure~\ref{fig:l3-cases} illustrates concrete errors underlying these differences. In the portrait, GPT retains the monochrome palette, the adult holding the child, and the right-hand curtain. Gemini introduces colored clothing and changes relative poses. Gemini scores higher in aesthetics, but PAQS falls from GPT's 0.5261 to 0.3039. The lost color scheme and spatial relationships represent content alteration rather than appropriate omission of texture.

The high-heeled shoe illustrates another form of content drift. GPT preserves the shoe silhouette and major color regions, whereas Gemini extends decorative dots beyond the shoe, changing the pattern's placement and coverage. The latter still receives an aesthetic score of 6.7433 but a PAQS of only 0.0352. Generating decorative details does not ensure their compatibility with the input object's structure.

Failures also include blank outputs and perceptual distortion. In Table~\ref{tab:l2_model_performance}, both StarVector and OmniSVG have higher mean LPIPS than the white-image baseline. Their average perceptual error exceeds that of a blank output, showing why LPIPS alone is insufficient to assess whether a generated SVG retains meaningful content.

\section{Conclusion}
We introduce SVG-Scope, a 3,497-sample benchmark covering clean reconstruction, perturbed restoration, and photo-to-SVG abstraction. SVGAes and PAQS-SVG improve agreement with human judgments on their respective validation sets, complementing reference-image metrics with aesthetic and photo-conditioned preference evaluation.

Leading methods change across tasks and evaluation dimensions. Compound perturbations challenge geometric recovery, while photo-to-SVG abstraction can improve aesthetics at the expense of source content. These findings identify distinct goals for future models: recovering graphic structure and simplifying photographs while preserving objects, spatial relationships, and visual attributes. Broader model coverage and independent human evaluation can further assess the generality of these findings and evaluators.

\clearpage

\section*{AI Disclosure Statement}
The author used generative AI tools to assist with literature searches and synthesis, figure preparation, preliminary screening of L3 photographs, and manuscript translation and polishing. The initial manuscript draft was written by the author. Coding assistants, including Codex, supported code implementation and debugging. The author made the final research and editorial decisions and takes full responsibility for the scientific claims, methods, and results reported in this paper.

\section*{Image Credits}
Dataset examples shown in the main text are sourced from SArena, VisAnatomy, gilbarbara/logos, COCO, Open Images, ADE20K, and SUN397.

\clearpage
\end{document}